\documentclass[runningheads]{LaTeX2e_Proceedings_Templates/llncs}

\usepackage{graphicx}
\usepackage{amsmath,amsfonts}
\usepackage{algorithmic}
\usepackage{algorithm}
\usepackage{array}
\usepackage[caption=false,font=normalsize,labelfont=sf,textfont=sf]{subfig}
\usepackage{textcomp}
\usepackage{stfloats}
\usepackage{url}
\usepackage[pagebackref,breaklinks,colorlinks]{hyperref}
\usepackage{verbatim}
\usepackage{cite}

\let\LaVAOriginalProof\proof
\let\LaVAOriginalEndProof\endproof
\let\proof\relax
\let\endproof\relax
\usepackage{amsthm}
\let\proof\LaVAOriginalProof
\let\endproof\LaVAOriginalEndProof

\usepackage{color}
\usepackage{soul}
\usepackage{xcolor}
\usepackage{multirow}
\usepackage{multicol}
\usepackage{pifont}
\usepackage{bm}
\usepackage{amssymb}
\usepackage{dsfont}
\usepackage{upgreek}
\usepackage{colortbl}
\usepackage{adjustbox}
\usepackage{enumitem}
\usepackage{booktabs}
\usepackage{makecell}

\usepackage{bbding}
\let\LaVABbdingCross\Cross
\let\Cross\relax
\usepackage{marvosym}

\let\Cross\LaVABbdingCross

\def\etal{\textit{et al}.}

\begin{document}

\title{LaVA: Flexible Machine Unlearning through Learnable Vector Arithmetic}

\author{
Yuting Xu\inst{1,2} \and
Xiaokun Yang\inst{3,4} \and
Jian Liang\inst{3,4} \and
Xiao-Yu Zhang\inst{1,2}(\Letter)
}

\authorrunning{Y. Xu et al.}

\institute{
Institute of Information Engineering, Chinese Academy of Sciences
\and
School of Cyber Security, University of Chinese Academy of Sciences
\and
NLPR \& MAIS, Institute of Automation, Chinese Academy of Sciences
\and
School of Artificial Intelligence, University of Chinese Academy of Sciences
}

\maketitle

\begingroup
\renewcommand{\thefootnote}{}
\footnotetext{
Y. Xu and X. Yang --- Contributed equally to this work.
(\email{rainyxu825@gmail.com, yyyxkun02@gmail.com})
}
\endgroup

\begin{abstract}
Machine unlearning (MU) aims to remove the influence of specific data from a trained model without retraining from scratch.
Existing approximate methods often operate in the full parameter space, making them prone to catastrophic degradation when the remaining data is limited.
We propose Learnable Vector Arithmetic (LaVA), which decomposes unlearning into two task vectors---a forgetting vector and a remaining vector---obtained by subtracting the original model weights from models fine-tuned on the respective data subsets.
These vectors are recombined with the original model via learnable layer-wise scaling coefficients, confining optimization to a low-dimensional space that enables stable forgetting and retention even with as little as 5\% of the remaining data.
Furthermore, we observe that the widely used accuracy gap metric fails to capture differences at the output distribution level.
We adopt Jensen--Shannon (JS) divergence as the evaluation metric, which provides a fine-grained, bounded, and symmetric measure of distributional similarity between the unlearned model and the retrained model.
Extensive experiments across three benchmarks and four forgetting scenarios demonstrate that LaVA consistently outperforms existing methods in both aggregate performance and distributional fidelity.

\end{abstract}

\section{Introduction}

Machine unlearning (MU)\cite{bourtoule2021machine,graves2021amnesiac} is a learning inversion process, crafted to eliminate the impact of specific data points on a pre-trained machine learning model.
It emerged in response to privacy protection regulations such as ‘the right to be forgotten’ enshrined in the General Data Protection Regulation (GDPR)~\cite{hoofnagle2019european}.
Beyond complying with GDPR, MU can also serve as an ideal solution for addressing issues such as label confusion~\cite{goel2022towards,kurmanji2024towards} and backdoor attacks~\cite{liu2022backdoor,gu2019badnets} in training datasets, ensuring both the privacy and security of the models. 
Recently, MU's scope and significance have rapidly expanded to tackle the prevention of text-to-image generative models~\cite{tsai2023ring,gandikota2023erasing} from generating harmful or illegal images, and the removal of sensitive information from LLMs~\cite{liu2024rethinking,shi2025muse}.

MU methods are generally classified into exact and approximate unlearning.
Exact unlearning removes the influence of target data by retraining the model from scratch without it, but this approach is computationally expensive and often infeasible for large-scale models~\cite{yao2024machine,yao2024large}.
Consequently, approximate unlearning has gained attention as a more practical alternative~\cite{chien2023efficient}.
However, existing approximate unlearning methods face two key limitations. 
 First, methods that directly optimize in the full parameter space~\cite{goel2022towards,kurmanji2024towards} are prone to catastrophic degradation of performance on the remaining data, especially when $D_r$ is limited. 
 Second, most methods treat forgetting and retention as a single joint optimization, lacking an explicit mechanism to decouple and balance these conflicting objectives. 
 These issues motivate a more structured approach that operates in a low-dimensional, controllable space while explicitly addressing both objectives.

To address the challenges mentioned above, we propose a novel and flexible method called Learnable Vector Arithmetic (LaVA).
Specifically, LaVA fine-tunes the original model on the forgetting set and the remaining set separately, and subtracts the original weights to obtain a forgetting vector and a remaining vector that capture the parameter shifts toward each objective.      
These vectors are combined with the original model through learnable layer-wise scaling terms~\cite{wortsman2022model} to approximate the retrained model. 
Since only the low-dimensional scaling terms are optimized, LaVA can flexibly integrate various loss functions and optimization strategies, and we further employ gradient projection to resolve conflicts between the forgetting and remaining objectives.

Moreover, retraining from scratch is widely regarded as the gold standard~\cite{xu2023survey, nguyen2022survey, tarun2023fast, jia2023model, liu2024survey}, yet prior studies typically use the performance gap~\cite{jia2023model, golatkar2020eternal, chen2023boundary, fan2024salun} as the primary evaluation metric.    
We argue that this metric overlooks differences at the output distribution level.               
To address this, we propose using Jensen-Shannon (JS) divergence to measure model similarity by comparing probability distributions, providing a bounded, symmetric, and fine-grained assessment of unlearning fidelity.  
Additionally,  we implement a comprehensive experimental setup, including class-wise forgetting, random-data forgetting, confusion correction, and backdoor removal~\cite{goel2024corrective}.
Extensive experiments across diverse forgetting scenarios demonstrate that LaVA consistently outperforms existing methods, regardless of whether the entire remaining dataset or only a limited subset is available. 
\textbf{To summarize, our contributions include}:  
\begin{itemize}[leftmargin=2em, labelsep=0.5em]
    \item We develop a new machine unlearning method, LaVA, which utilizes two vectors to achieve the desired approximate unlearning.
    LaVA is a flexible and general method that can integrate with various loss functions and optimization techniques.
    \item We analyze the shortcomings of the accuracy gap metric and propose using JS divergence to evaluate the similarity between the unlearned model and the retrained model. This metric provides a fine-grained and robust analysis from the perspective of model outputs.
    \item Considering the various real-world forgetting requests, we implement comprehensive and extensive experimental settings.
    The results demonstrate that LaVA produces competitive outcomes across all scenarios even with limited remaining data.
\end{itemize}
\section{Related Work}

MU provides the ability for trained models to selectively remove specific data points and their influence from the model~\cite{zhao2024what}. 
Existing MU methods fall broadly into two categories: exact unlearning and approximate unlearning \cite{li2024machine}.
SISA~\cite{bourtoule2021machine} is a classic exact unlearning method, which divides the training dataset into mutually exclusive shards and trains the model on these discrete fragments.
Ullah~\etal~\cite{ullah2021machine} propose a complementary approach of maintaining a history of the model's parameters, thereby facilitating precise unlearning. This has been found particularly effective in empirical risk minimization settings.
In approximate unlearning, 
a naive method is to fine-tune $\theta_o$ on $D_r$, leveraging catastrophic forgetting~\cite{xu2023survey,serra2018overcoming}.
Numerous variations like random labels~\cite{graves2021amnesiac}, gradient ascent~\cite{thudi2022unrolling}, and fine-tuning specified layers~\cite{goel2022towards} have been developed following the fine-tune method~\cite{warnecke2021machine}.
Besides the above paradigms, Knowledge Distillation (KD) is also commonly used in approximate unlearning. 
Bad-T~\cite{chundawat2023can} and SCRUB~\cite{kurmanji2024towards} each propose a teacher-student paradigm in which selective knowledge transfer is performed toward the student model, but they differ in their teacher-student objectives.
SSD~\cite{foster2024fast} utilizes the Fisher Information Matrix to identify and selectively dampen parameters predominantly associated with the forgetting set. 
AMUN~\cite{ebrahimpour2025not} fine-tunes the model on adversarial examples corresponding to the forget samples to localize decision boundary adjustments.
Orthogonally, Task Arithmetic~\cite{ilharco2023editing} shows that adding or subtracting task vectors in weight space can edit model capabilities, and Model Soup~\cite{wortsman2022model} demonstrates the benefit of interpolating multiple fine-tuned checkpoints.
These works operate in a single-objective editing setting with a global scaling coefficient. 
Our method extends this vector arithmetic paradigm to the MU setting by introducing two decoupled vectors with learnable layer-wise scaling to balance the conflicting objectives of forgetting and retention.

\section{Methodology}

To address the conflicting objectives of forgetting and retention within a unified weight-space framework, we propose Learnable Vector Arithmetic (LaVA). 
 LaVA employs two task vectors---a forgetting vector and a remaining vector---combined with the original model via learnable layer-wise scaling coefficients.

\subsection{Construction and learning stage}

\textbf{Problem setup.}
Let $D=\{(x_i, y_i)\}_{i=1}^N$ denote the original training dataset, which is partitioned into a forgetting set $D_f$ and a remaining set $D_r$ ($D_f \cup D_r = D$, $D_f \cap D_r = \varnothing$). We denote the original model as $\theta_o$, the retrained model (trained from scratch on $D_r$) as $\theta_r$, and the unlearned model as $\theta_u$. The test set is denoted as $D_t$. The goal of machine unlearning is to produce $\theta_u$ that closely approximates $\theta_r$ without full retraining.

\begin{figure*}[tbp]
\centering
\includegraphics[width=1.0\textwidth]{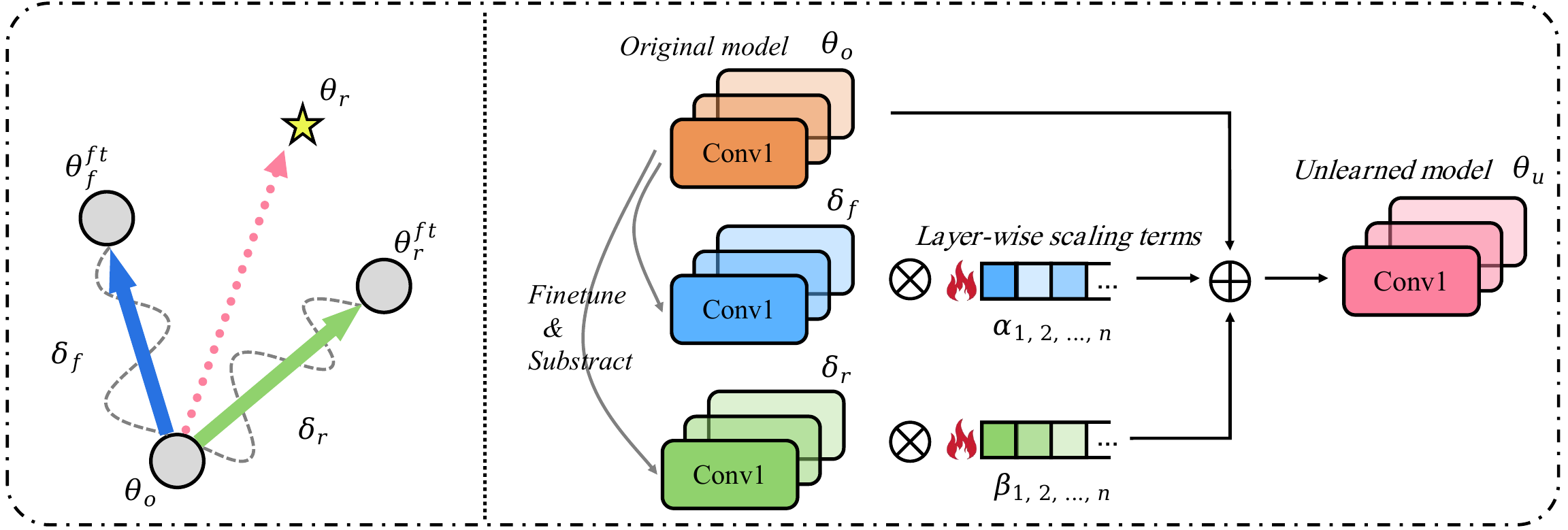} 
\caption{Overview of our proposed LaVA method. $\theta_{o}$ indicates original model, $\theta^{ft}_f$ obtained by $\theta_{o}$ fine-tuned on $D_f$, $\theta^{ft}_r$ obtained by $\theta_{o}$ fine-tuned on $D_r$. The forgetting vector $\delta_f$ = $\theta^{ft}_f - \theta_{o}$, and the remaining vector $\delta_r$ = $\theta^{ft}_r - \theta_{o}$.}
\label{fig:pipeline}
\end{figure*}

We structure our method into two stages: vector construction and learning the unlearned model through adaptive layer-wise interpolation, as shown in Fig.~\ref{fig:pipeline}.
First, we fine-tune $\theta_o$ on $D_f$ and $D_r$ respectively, deriving fine-tuned forgetting model $\theta^{ft}_f$ and fine-tuned remaining model $\theta^{ft}_r$.
Subsequently, the forgetting vector $\delta_f$ and remaining vector $\delta_r$ are defined by the element-wise subtraction between the corresponding fine-tuned model and $\theta_o$:
\begin{equation}
\begin{split}
    & \delta_f = \theta^{ft}_f - \theta_o, \\
    & \delta_r = \theta^{ft}_r - \theta_o.
\end{split}
\end{equation}
Because of catastrophic forgetting, the fine-tuning process enables the model to fit the unique data distributions of the two subsets~\cite{koh2017understanding}. 

In the learning stage, our goal is to preserve parameters relevant to the remaining data while selectively modifying those associated with the data to be forgotten. Recent advances in Model Editing~\cite{ilharco2023editing} and Model Soup~\cite{wortsman2022model} demonstrate that neural network parameter updates driven by small-scale data changes typically lie on near-linear manifolds in the weight space. Therefore, the combined use of $\delta_f$ and $\delta_r$ enables an effective approximation of the weight shifts induced by selective data removal and retention. 
Building on this, we subtract $\delta_f$ from $\theta_o$ with the learnable scaling term $\bm{\alpha}$ to facilitate the model's forgetting of $D_f$.
Concurrently, we augment $\theta_o$ with $\delta_r$ and introduce the scaling term $\bm{\beta}$ to preserve the model's performance on $D_r$.
Instead of using uniform weights throughout the model, we implement a more refined approach by assigning learnable scaling terms $\bm{\alpha}$ and $\bm{\beta}$ to each layer of the model~\cite{wortsman2022model}.
The process is formulated as:
\begin{equation}
    \theta_u = \theta_o - \bm{\alpha} \otimes \delta_f + \bm{\beta} \otimes \delta_r,
\end{equation}
where $\otimes$ indicates the element-wise product, $\bm{\alpha} \in {\mathcal{R}^{d\times1}}$ and $\bm{\beta} \in {\mathcal{R}^{d\times1}}$ are both learnable, $d$ denotes the number of parameter layers in the vector. 
The per-layer formulation introduces only $2d$ additional parameters, keeping the optimization tractable while providing layer-specific control that accounts for the heterogeneous roles of different layers in forgetting and retention.  


\subsection{Objective function and optimization strategies}
The learnable scaling terms $\bm{\alpha}$ and $\bm{\beta}$ can be optimized using loss functions that are designed to manage the dual objectives of data retention and performance forgetting.
Following NegGrad+~\cite{kurmanji2024towards}, to eliminate the influence of the forgetting data on the model, we maximize the CE loss on $D_f$.
To prevent the CE loss from increasing indefinitely and causing anomalies, we introduce a hinge loss to provide an upper bound:
\begin{equation}
    \mathcal{L}_{f} = \max(0, \text{BOUND} - \mathcal{L}_{CE}((x_f, y_f); \theta_u)),
\label{eq:loss_forget}
\end{equation}
where $\mathcal{L}_{CE}((x, y); \theta)$ indicates the CE loss. 
To maintain the model's performance on the remaining data, we minimize the CE loss on $D_r$ as a regularization term: 
\begin{equation}
    \mathcal{L}_{r} = \mathcal{L}_{CE}((x_r, y_r); \theta_u).
\label{eq:loss_remain}
\end{equation}

To achieve this dual objective, we introduce $\lambda$ as a weight to balance the loss function:
\begin{equation}
    \mathcal{L}(\bm{\alpha}, \bm{\beta}) = (1 - \lambda) \cdot \mathcal{L}_{f} + \lambda \cdot \mathcal{L}_{r}.
\label{eq:loss}
\end{equation}

\begin{figure}[ht]
\centering
\includegraphics[width=0.48\textwidth]{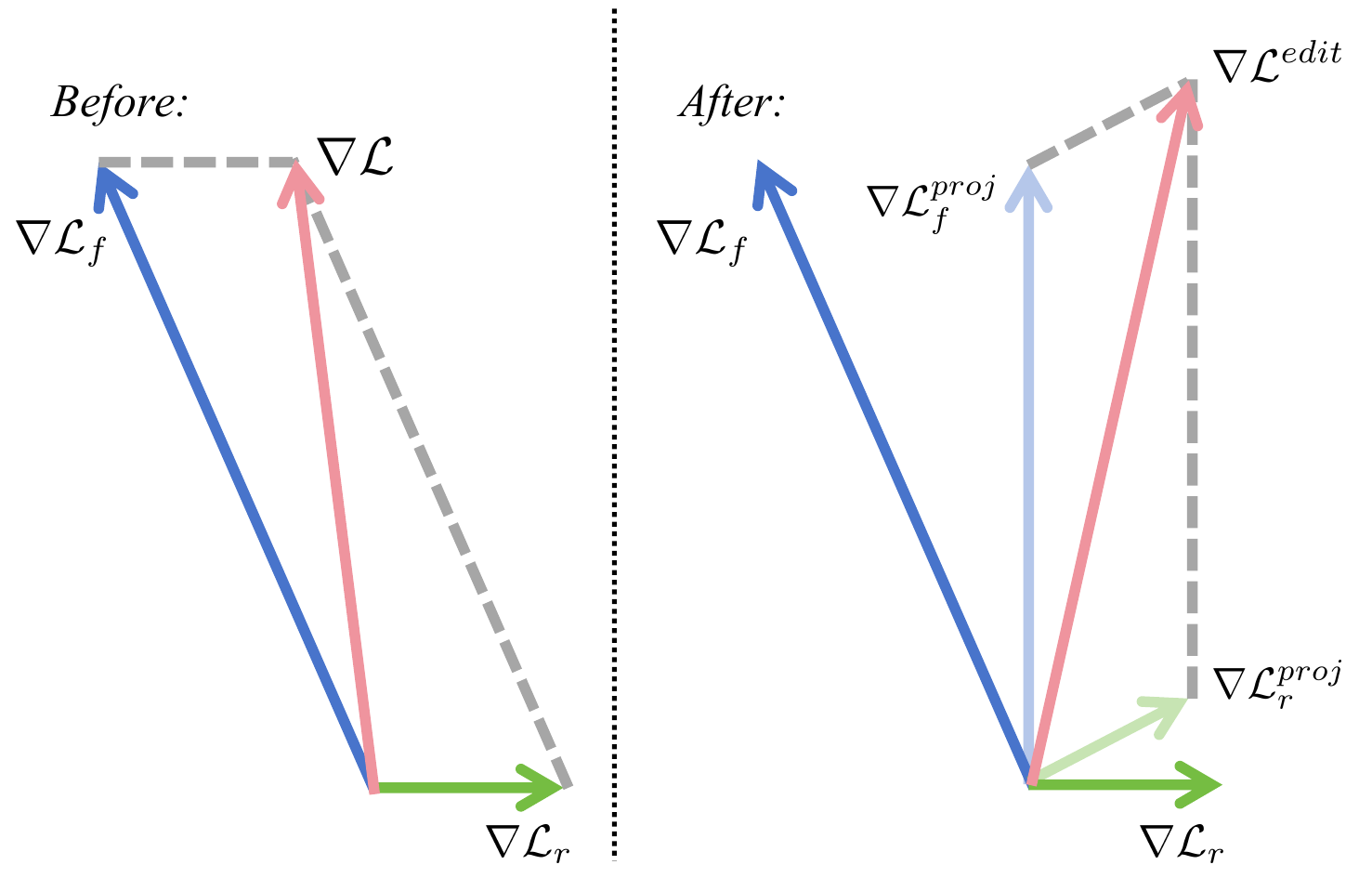} 
\caption{$ \nabla \mathcal{L}_f $ and $ \nabla \mathcal{L}_r $ are projected onto the orthogonal complement.}
\label{fig:gradient}
\end{figure}
To address the potential conflict between the optimization directions of $ \mathcal{L}_f $ and $ \mathcal{L}_r $, we leverage gradient projection techniques~\cite{ko2024boosting,chen2022class}.
As shown in Fig.~\ref{fig:gradient}, the gradients $ \nabla \mathcal{L}_f $ and $ \nabla \mathcal{L}_r $ are initially computed. We aim to resolve the inherent conflict by ensuring these gradients are aligned in a way that respects the objectives of both terms.
The first step in this process is to compute the projection of $ \nabla \mathcal{L}_f $ onto the orthogonal complement of $ \nabla \mathcal{L}_r $, denoted as $ \nabla \mathcal{L}_f^{\text{proj}} $.
This projection ensures that any component of $ \nabla \mathcal{L}_f $ that conflicts with $ \nabla \mathcal{L}_r $ is removed, maintaining the stability of the optimization process.
Similarly, we compute the projection of $ \nabla \mathcal{L}_r $ onto the orthogonal complement of $ \nabla \mathcal{L}_f $, denoted as $ \nabla \mathcal{L}_r^{\text{proj}} $, which further ensures that the gradient update from $ \mathcal{L}_r $ does not interfere with the learning objectives of $ \mathcal{L}_f $.
The process is formulated as:
\begin{equation}
\begin{split}
    & \nabla \mathcal{L}_f^{\text{proj}} = \nabla \mathcal{L}_f - \frac{\nabla \mathcal{L}_f \cdot \nabla \mathcal{L}_r}{\|\nabla \mathcal{L}_r\|^2} \nabla \mathcal{L}_r, \\
    & \nabla \mathcal{L}_r^{\text{proj}} = \nabla \mathcal{L}_r - \frac{\nabla \mathcal{L}_r \cdot \nabla \mathcal{L}_f}{\|\nabla \mathcal{L}_f\|^2} \nabla \mathcal{L}_f.
\end{split}
\end{equation}

After computing these projections, we combine the two components by adding them together, which allows the model to perform updates that respect both optimization objectives without introducing conflicts.
This approach ensures that the gradients for both the forgetting data and remaining objectives are balanced, leading to more efficient optimization:
\begin{equation}
    \nabla \mathcal{L}^{edit} = \nabla \mathcal{L}_f^{\text{proj}} + \nabla \mathcal{L}_r^{\text{proj}}.
\end{equation}

In summary, the gradient projection method resolves the directional conflict between $ \nabla \mathcal{L}_f $ and $ \nabla \mathcal{L}_r $, leading to a more stable and effective learning process that incorporates the dual objectives of executing forgetting while maintaining performance on the remaining data.

\definecolor{babyblueeyes}{rgb}{0.63, 0.79, 0.95}
\definecolor{beaublue}{rgb}{0.74, 0.83, 0.9}
\definecolor{lightgray}{rgb}{0.83, 0.83, 0.83}
\definecolor{gray2}{RGB}{232,232,232}
\definecolor{blush}{rgb}{0.87, 0.36, 0.51}

\section{Experiment}

\subsection{Setup}
\textbf{Datasets and models.}
Our primary experiments are conducted on CIFAR-10, CIFAR-100~\cite{krizhevsky2009learning} and Tiny-ImageNet~\cite{le2015tiny} to evaluate the effectiveness of unlearning algorithms in classification tasks. 
In these experiments, we employ ResNet-18~\cite{he2016deep} and VGG-16~\cite{simonyan2014very} as backbones and evaluate under four distinct unlearning scenarios to assess model performance.
Detailed dataset splits, hyperparameter settings, and metric definitions are provided in the Appendix.

\begin{figure*}[ht]
  \centering
  \setlength{\tabcolsep}{0pt}
  \begin{tabular}{ccc}
\includegraphics[width=0.75\textwidth,keepaspectratio]{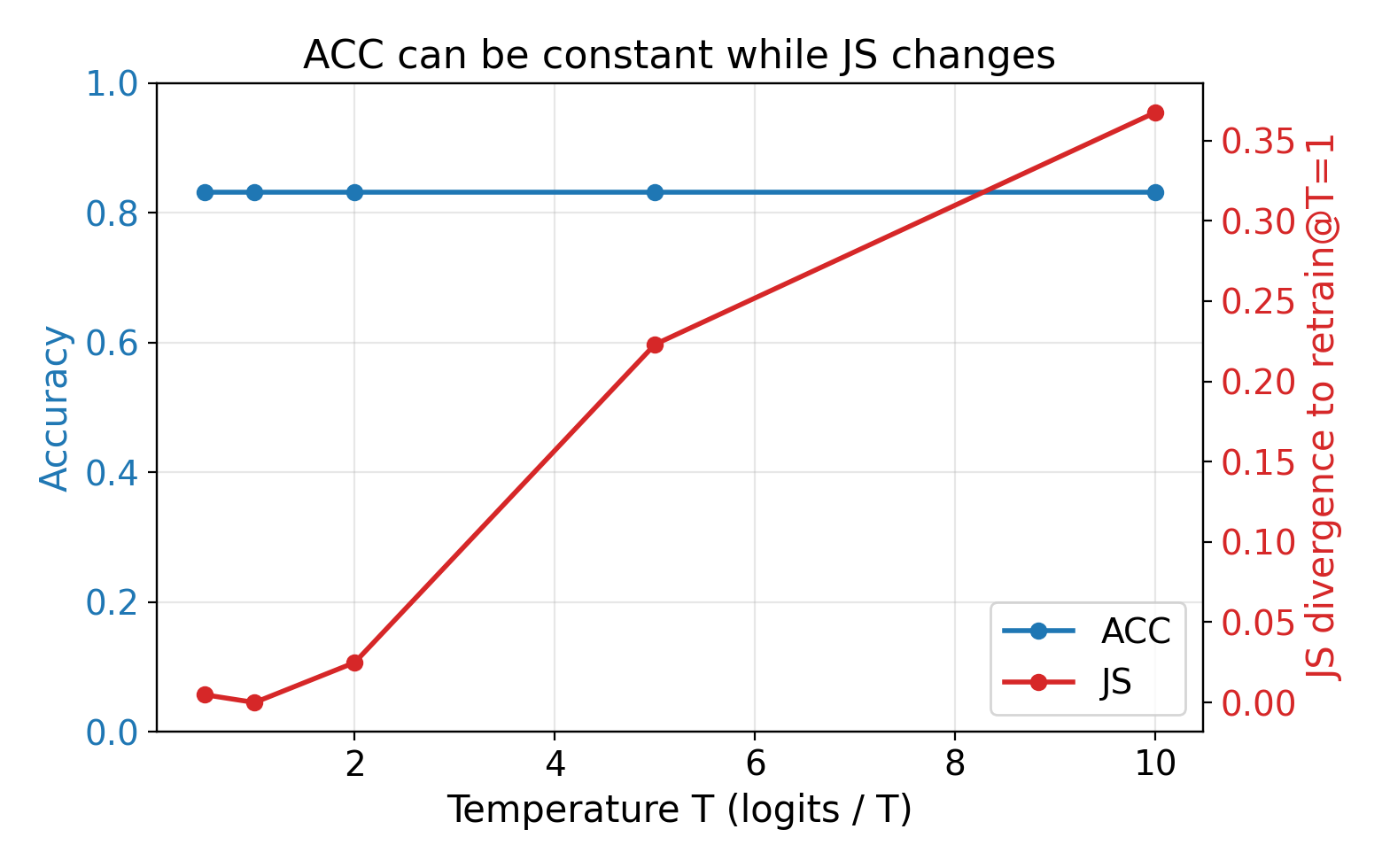} &
  \end{tabular}
  \caption{Empirical justification for JS divergence over Accuracy Gap via temperature scaling. 
  We apply temperature scaling (T) to the retrained model's outputs to redistribute probability masses without altering top-1 predictions.}
  \label{fig:distribution}
\end{figure*}

\textbf{Evaluation Metric.} The ideal machine unlearning (MU) process aims for the output distribution of the unlearned model to be indistinguishable from that of the gold-standard retrained model~\cite{xu2023survey, nguyen2022survey}.
 Previous studies primarily adopt the performance gap---aggregating accuracy on $D_f$, $D_r$, $D_t$, and MIA attack success rate---as the evaluation metric. 
However, these metrics only reflect hard-label predictions and can miss critical distributional shifts.
To demonstrate this, we apply temperature scaling to the retrained model's outputs: as shown in Fig.~\ref{fig:distribution}, the top-1 accuracy remains constant (Accuracy Gap$=$0) while the underlying probability mass redistributes significantly, confirming that the performance gap fails to capture changes in the model's output distribution. 

To address these limitations, we adopt Jensen-Shannon (JS) divergence as our primary metric.
JS divergence is symmetric, bounded within $[0,1]$, and operates on soft probabilities rather than hard labels, providing a fine-grained measure of distributional similarity. 
The JS divergence between the output distributions  $P$ and $Q$ is formulated as:
\begin{equation}
JS(P | Q) = \frac{1}{2} KL(P | M) + \frac{1}{2} KL(Q | M),
\end{equation}
where $M = \frac{1}{2}(P + Q)$. Unlike ZRF~\cite{chundawat2023can}, which compares $\theta_u$ to a randomly initialized model, we directly calculate the divergence between $\theta_u$ and $\theta_r$ to bypass the noise introduced by random initialization, providing a rigorous and direct assessment of unlearning fidelity.



\subsection{Class-wise forgetting}
In this section, we evaluate the efficacy of LaVA in selectively erasing category-specific features within the class-wise forgetting scenario. 
As shown in Table \ref{tb:class_combined}, we observe that LaVA achieves the best scores on both the average performance gap and the average JS divergence for the CIFAR-10 dataset. 
On Tiny-ImageNet dataset, LaVA consistently achieves the second-highest performance across both primary evaluation metrics. 
Specifically, on CIFAR-10, LaVA achieves a remarkably low Avg. of 0.10 and an Avg.JS of 0.1287, significantly outperforming approximate methods such as $\ell_1$-sparse and SalUn.

\begin{table*}[htbp]
\centering
\belowrulesep=0pt
\aboverulesep=0pt
\renewcommand{\arraystretch}{1.1}
\caption{Unlearning evaluation in the \textbf{class-wise forgetting} scenario (5\% $D_r$). 
Results for \textbf{CIFAR-10} and \textbf{Tiny-ImageNet} are presented side-by-side for each method.
The best result is indicated in \textcolor{blush}{\textbf{blush}}, and the second-best result is in \textbf{bold}.
}
\label{tb:class_combined}
\resizebox{1.0\textwidth}{!}{%
\begin{tabular}{@{}lcccccccc|cccccccc@{}}
\toprule \toprule
\multirow{2}{*}{Method} & \multicolumn{8}{c|}{CIFAR-10 (5\% $D_r$)} & \multicolumn{8}{c}{Tiny-ImageNet (5\% $D_r$)} \\ 
\cmidrule{2-9} \cmidrule{10-17}
& Acc($D_r$) & Acc($D_f$) & Acc($D_t$) & MIA & \cellcolor{gray2}Avg.($\downarrow$) & JS($D_f$) & JS($D_t$) & \cellcolor{lightgray}Avg. JS($\downarrow$) 
& Acc($D_r$) & Acc($D_f$) & Acc($D_t$) & MIA & \cellcolor{gray2}Avg.($\downarrow$) & JS($D_f$) & JS($D_t$) & \cellcolor{lightgray}Avg. JS($\downarrow$) \\ 
\midrule

Retrain 
& 99.32 & 0.00 & 92.40 & 100.00 & \cellcolor{gray2}- & - & - & \cellcolor{lightgray}- 
& 99.97 & 0.00 & 60.36 & 100.00 & \cellcolor{gray2}- & - & - & \cellcolor{lightgray}- \\ 
\midrule

Finetune 
& 98.05 & 85.23 & 91.15 & 59.72 & \cellcolor{gray2}32.00 & 0.5574 & 0.0459 & \cellcolor{lightgray}0.3017 
& 99.74 & 99.11 & 58.23 & 15.99 & \cellcolor{gray2}46.37 & 0.6397 & 0.1743 & \cellcolor{lightgray}0.4070 \\ 

CF-k~\cite{goel2022towards} 
& 99.24 & 92.66 & 92.41 & 60.07 & \cellcolor{gray2}33.17 & 0.6024 & 0.0400 & \cellcolor{lightgray}0.3212 
& 99.85 & 99.48 & 58.96 & 14.47 & \cellcolor{gray2}46.63 & 0.6511 & 0.1717 & \cellcolor{lightgray}0.4114 \\ 

EU-k~\cite{goel2022towards} 
& 87.20 & 0.00 & 84.47 & 100.00 & \cellcolor{gray2}5.01 & 0.2509 & 0.0933 & \cellcolor{lightgray}0.1721 
& 11.46 & 0.00 & 10.88 & 100.00 & \cellcolor{gray2}34.50 & 0.4002 & 0.4712 & \cellcolor{lightgray}0.4357 \\ 

NegGrad+~\cite{kurmanji2024towards} 
& 96.48 & 39.45 & 89.62 & 89.48 & \cellcolor{gray2}13.90 & 0.4187 & 0.0560 & \cellcolor{lightgray}0.2374 
& 98.80 & 89.53 & 55.86 & 46.98 & \cellcolor{gray2}37.05 & 0.5526 & 0.1961 & \cellcolor{lightgray}0.3744 \\ 

Fisher~\cite{golatkar2020eternal} 
& 98.99 & 8.93 & 92.17 & 100.00 & \cellcolor{gray2}2.37 & 0.2825 & 0.0402 & \cellcolor{lightgray}\textbf{0.1613} 
& 99.89 & 0.00 & 59.04 & 100.00 & \cellcolor{gray2}\textbf{\color{blush}0.35} & 0.3117 & 0.1692 & \cellcolor{lightgray}\textbf{\color{blush}0.2405} \\ 

Bad-T~\cite{chundawat2023can} 
& 98.31 & 1.45 & 91.04 & 100.00 & \cellcolor{gray2}\textbf{0.95} & 0.4653 & 0.0518 & \cellcolor{lightgray}0.2586 
& 96.66 & 18.25 & 50.71 & 96.34 & \cellcolor{gray2}8.72 & 0.4040 & 0.2389 & \cellcolor{lightgray}0.3215 \\ 

Scrub~\cite{kurmanji2024towards} 
& 96.29 & 0.00 & 90.20 & 100.00 & \cellcolor{gray2}1.31 & 0.3108 & 0.0542 & \cellcolor{lightgray}0.1825 
& 94.87 & 0.00 & 55.89 & 100.00 & \cellcolor{gray2}2.39 & 0.3733 & 0.1982 & \cellcolor{lightgray}0.2857 \\ 

$\ell_1$-sparse~\cite{jia2023model} 
& 98.66 & 70.77 & 92.12 & 88.63 & \cellcolor{gray2}20.77 & 0.4269 & 0.0414 & \cellcolor{lightgray}0.2342 
& 99.66 & 98.86 & 58.32 & 16.99 & \cellcolor{gray2}46.05 & 0.6328 & 0.1741 & \cellcolor{lightgray}0.4035 \\ 

SalUn~\cite{fan2024salun} 
& 92.44 & 7.61 & 85.86 & 99.69 & \cellcolor{gray2}5.33 & 0.4409 & 0.0826 & \cellcolor{lightgray}0.2617 
& 59.09 & 0.86 & 35.39 & 94.73 & \cellcolor{gray2}18.00 & 0.5429 & 0.3369 & \cellcolor{lightgray}0.4399 \\ \midrule

\textbf{LaVA} 
& 99.11 & 0.00 & 92.58 & 100.00 & \cellcolor{gray2}{\textbf{\color{blush}0.10}} & 0.2179 & 0.0394 & \cellcolor{lightgray}{\textbf{\color{blush}0.1287}} 
& 99.81 & 0.50 & 58.19 & 100.00 & \cellcolor{gray2}\textbf{0.70} & 0.3239 & 0.1897 & \cellcolor{lightgray}\textbf{0.2568} \\ 

\bottomrule \bottomrule
\end{tabular}%
}
\end{table*}

Notably, LaVA’s performance is exceptionally close to the gold standard, even with limited remaining data. 
While some baselines like EU-k suffer from catastrophic performance degradation on the remaining dataset, LaVA maintains a high remaining accuracy of 99.81, nearly matching the retrained model. 
This superior performance may be attributed to our learnable vector arithmetic, which adaptively optimizes low-dimensional layer-wise scaling parameters rather than the entire parameter space. 
These results validate the robustness and effectiveness of our method.



\subsection{Random data forgetting}

Random data forgetting is more challenging than class-wise forgetting: the forget and retain samples share the same classes, so the model must selectively remove individual instances without disrupting visually similar neighbors. 
Table~\ref{tb:random_combined} reports results under the 5\% $D_r$ constraint.

\vspace{-8pt}
\begin{table*}[htbp]
\centering
\belowrulesep=0pt
\aboverulesep=0pt
\renewcommand{\arraystretch}{1.1}
\caption{Unlearning evaluation in the \textbf{random data forgetting} scenario (5\% $D_r$) on \textbf{CIFAR-10} and \textbf{CIFAR-100} using ResNet-18.}
\label{tb:random_combined}
\resizebox{1.0\textwidth}{!}{%
\begin{tabular}{@{}lcccccccc|cccccccc@{}}
\toprule \toprule
\multirow{2}{*}{Method} & \multicolumn{8}{c|}{CIFAR-10 (5\% $D_r$)} & \multicolumn{8}{c}{CIFAR-100 (5\% $D_r$)} \\ 
\cmidrule{2-9} \cmidrule{10-17}
& Acc($D_r$) & Acc($D_f$) & Acc($D_t$) & MIA & \cellcolor{gray2}Avg.($\downarrow$) & JS($D_f$) & JS($D_t$) & \cellcolor{lightgray}Avg. JS($\downarrow$) 
& Acc($D_r$) & Acc($D_f$) & Acc($D_t$) & MIA & \cellcolor{gray2}Avg.($\downarrow$) & JS($D_f$) & JS($D_t$) & \cellcolor{lightgray}Avg. JS($\downarrow$) \\ 
\midrule

Retrain 
& 99.30 & 77.60 & 91.18 & 58.34 & \cellcolor{gray2}- & - & - & \cellcolor{lightgray}- 
& 99.86 & 54.96 & 68.13 & 69.96 & \cellcolor{gray2}- & - & - & \cellcolor{lightgray}- \\ 
\midrule

Finetune 
& 98.26 & 94.62 & 90.70 & 40.15 & \cellcolor{gray2}9.18 & 0.1254 & 0.0505 & \cellcolor{lightgray}0.0880 
& 99.55 & 99.49 & 69.77 & 10.31 & \cellcolor{gray2}26.53 & 0.2846 & 0.1423 & \cellcolor{lightgray}0.2134 \\ 

CF-k~\cite{goel2022towards} 
& 99.33 & 97.83 & 92.15 & 31.32 & \cellcolor{gray2}12.06 & 0.1255 & 0.0450 & \cellcolor{lightgray}0.0852 
& 99.72 & 99.61 & 70.28 & 10.88 & \cellcolor{gray2}26.50 & 0.2861 & 0.1386 & \cellcolor{lightgray}0.2124 \\ 

EU-k~\cite{goel2022towards} 
& 85.76 & 61.98 & 81.32 & 79.43 & \cellcolor{gray2}15.03 & 0.2268 & 0.1173 & \cellcolor{lightgray}0.1720 
& 16.46 & 1.08 & 15.28 & 66.58 & \cellcolor{gray2}48.38 & 0.5305 & 0.5076 & \cellcolor{lightgray}0.5190 \\ 

NegGrad+~\cite{kurmanji2024towards} 
& 96.31 & 77.45 & 87.62 & 70.28 & \cellcolor{gray2}{\color{blush} \textbf{4.66}} & 0.1576 & 0.0652 & \cellcolor{lightgray}0.1114 
& 99.38 & 98.47 & 68.68 & 24.95 & \cellcolor{gray2}22.39 & 0.2728 & 0.1431 & \cellcolor{lightgray}0.2080 \\ 

Fisher~\cite{golatkar2020eternal} 
& 99.11 & 97.24 & 91.82 & 34.64 & \cellcolor{gray2}11.04 & 0.1224 & 0.0457 & \cellcolor{lightgray}0.0840 
& 99.68 & 99.50 & 69.87 & 8.36 & \cellcolor{gray2}27.01 & 0.2852 & 0.1407 & \cellcolor{lightgray}0.2130 \\ 

Bad-T~\cite{chundawat2023can} 
& 91.04 & 29.99 & 80.22 & 99.58 & \cellcolor{gray2}27.02 & 0.4128 & 0.1168 & \cellcolor{lightgray}0.2648 
& 91.07 & 33.04 & 56.00 & 98.07 & \cellcolor{gray2}\textbf{17.74} & 0.4306 & 0.2206 & \cellcolor{lightgray}0.3256 \\ 

Scrub~\cite{kurmanji2024towards} 
& 92.13 & 54.79 & 83.49 & 99.91 & \cellcolor{gray2}19.81 & 0.3379 & 0.1058 & \cellcolor{lightgray}0.2219 
& 85.27 & 0.17 & 55.69 & 99.99 & \cellcolor{gray2}27.96 & 0.4980 & 0.2166 & \cellcolor{lightgray}0.3573 \\ 

$\ell_1$-sparse~\cite{jia2023model} 
& 98.62 & 95.30 & 91.39 & 41.03 & \cellcolor{gray2}8.97 & 0.1145 & 0.0458 & \cellcolor{lightgray}{\color{blush} \textbf{0.0802}} 
& 99.24 & 98.90 & 69.42 & 14.26 & \cellcolor{gray2}25.39 & 0.2675 & 0.1375 & \cellcolor{lightgray}\textbf{0.2025} \\ 

SalUn~\cite{fan2024salun} 
& 85.71 & 25.44 & 74.67 & 99.11 & \cellcolor{gray2}30.76 & 0.4455 & 0.1480 & \cellcolor{lightgray}0.2967 
& 61.58 & 3.37 & 39.76 & 91.61 & \cellcolor{gray2}34.97 & 0.5926 & 0.3498 & \cellcolor{lightgray}0.4712 \\ 

LaVA 
& 99.06 & 95.82 & 91.85 & 51.70 & \cellcolor{gray2}\textbf{6.44} & 0.1201 & 0.0448 & \cellcolor{lightgray}\textbf{0.0825} 
& 98.55 & 89.40 & 66.57 & 53.41 & \cellcolor{gray2}{\color{blush} \textbf{13.46}} & 0.2543 & 0.1484 & \cellcolor{lightgray}{\color{blush} \textbf{0.2014}} \\ 

\bottomrule \bottomrule
\end{tabular}%
}
\end{table*}
\vspace{-8pt}
On CIFAR-100, LaVA ranks first on both primary metrics. On CIFAR-10, LaVA achieves the second-best Avg. and a competitive Avg.~JS, closely matching $\ell_1$-sparse.
Two observations emerge from cross-dataset comparison.
First, baselines exhibit instability as complexity grows. NegGrad+ achieves the lowest Avg.~on CIFAR-10  but degrades to 22.39 on CIFAR-100; EU-k collapses entirely (Acc($D_r$)=16.46). 
In contrast, LaVA degrades gracefully, maintaining Acc($D_r$)$\geq$98.55 on both datasets.
Second, aggressive forgetting methods sacrifice utility. 
EU-k and Scrub drive Acc($D_f$) close to zero but suffer catastrophic remaining-set degradation---an unacceptable trade-off since the retrained model itself retains low accuracy on $D_f$.
LaVA avoids both failure modes by optimizing low-dimensional scaling terms rather than full parameters, preserving generalization even when only 5\% of $D_r$ is available.

\subsection{Confusion correction}

In this section, we evaluate the performance of LaVA in the confusion correction scenario, which requires the model to rectify misclassification errors by unlearning a specific set of erroneously labeled instances. 
Table~\ref{tb:confusion_combined} presents our experimental results, which demonstrate LaVA's superior performance.
\begin{table*}[htbp]
\centering
\belowrulesep=0pt
\aboverulesep=0pt
\renewcommand{\arraystretch}{1.1}
\caption{Unlearning evaluation in the \textbf{confusion correction} scenario (5\% $D_r$) on \textbf{CIFAR-10} and \textbf{CIFAR-100} using VGG-16.
}
\label{tb:confusion_combined}
\resizebox{1.0\textwidth}{!}{%
\begin{tabular}{@{}lcccccccc|cccccccc@{}}
\toprule \toprule
\multirow{2}{*}{Method} & \multicolumn{8}{c|}{CIFAR-10 (5\% $D_r$)} & \multicolumn{8}{c}{CIFAR-100 (5\% $D_r$)} \\ 
\cmidrule{2-9} \cmidrule{10-17}
& Acc($D_r$) & Acc($D_f$) & Acc($D_t$) & IC-Err & \cellcolor{gray2}Avg.($\downarrow$) & JS($D_f$) & JS($D_t$) & \cellcolor{lightgray}Avg. JS($\downarrow$) 
& Acc($D_r$) & Acc($D_f$) & Acc($D_t$) & IC-Err & \cellcolor{gray2}Avg.($\downarrow$) & JS($D_f$) & JS($D_t$) & \cellcolor{lightgray}Avg. JS($\downarrow$) \\ 
\midrule

Retrain 
& 99.24 & 0.43 & 91.52 & 8.25 & \cellcolor{gray2}- & - & - & \cellcolor{lightgray}- 
& 96.57 & 0.12 & 66.68 & 44.89 & \cellcolor{gray2}- & - & - & \cellcolor{lightgray}- \\ 
\midrule

Finetune 
& 96.08 & 3.23 & 88.98 & 11.09 & \cellcolor{gray2}\textbf{2.83} & 0.0769 & 0.0639 & \cellcolor{lightgray}\textbf{0.0704} 
& 93.57 & 49.85 & 61.25 & 69.29 & \cellcolor{gray2}20.64 & 0.5649 & 0.2763 & \cellcolor{lightgray}0.4206 \\ 

CF-k~\cite{goel2022towards} 
& 96.82 & 49.15 & 86.27 & 35.37 & \cellcolor{gray2}20.88 & 0.2697 & 0.0794 & \cellcolor{lightgray}0.1745 
& 97.72 & 82.02 & 64.63 & 58.65 & \cellcolor{gray2}24.72 & 0.5489 & 0.2169 & \cellcolor{lightgray}0.3829 \\ 

EU-k~\cite{goel2022towards} 
& 96.57 & 47.25 & 86.02 & 36.20 & \cellcolor{gray2}20.74 & 0.2682 & 0.0800 & \cellcolor{lightgray}0.1741 
& 97.00 & 55.29 & 65.07 & 53.28 & \cellcolor{gray2}16.40 & 0.4536 & 0.2153 & \cellcolor{lightgray}0.3345 \\ 

NegGrad+~\cite{kurmanji2024towards} 
& 92.79 & 3.13 & 84.62 & 32.79 & \cellcolor{gray2}10.15 & 0.1828 & 0.0884 & \cellcolor{lightgray}0.1356 
& 92.18 & 48.30 & 63.03 & 52.48 & \cellcolor{gray2}15.95 & 0.4246 & 0.2260 & \cellcolor{lightgray}0.3253 \\ 

Fisher~\cite{golatkar2020eternal} 
& 94.93 & 52.22 & 83.18 & 44.18 & \cellcolor{gray2}25.09 & 0.2640 & 0.0883 & \cellcolor{lightgray}0.1761 
& 95.39 & 85.49 & 61.39 & 64.84 & \cellcolor{gray2}27.95 & 0.5766 & 0.2352 & \cellcolor{lightgray}0.4059 \\ 

Bad-T~\cite{chundawat2023can} 
& 97.78 & 29.88 & 88.31 & 25.65 & \cellcolor{gray2}12.88 & 0.4803 & 0.1364 & \cellcolor{lightgray}0.3084 
& 94.89 & 46.73 & 66.16 & 47.33 & \cellcolor{gray2}\textbf{12.82} & 0.3906 & 0.2081 & \cellcolor{lightgray}\textbf{0.2993} \\ 

Scrub~\cite{kurmanji2024towards} 
& 91.52 & 36.62 & 79.48 & 69.79 & \cellcolor{gray2}29.37 & 0.4297 & 0.1285 & \cellcolor{lightgray}0.2791 
& 90.62 & 41.50 & 62.04 & 56.31 & \cellcolor{gray2}15.85 & 0.4180 & 0.2282 & \cellcolor{lightgray}0.3231 \\ 

$\ell_1$-sparse~\cite{jia2023model} 
& 89.69 & 4.40 & 83.91 & 18.02 & \cellcolor{gray2}7.72 & 0.1212 & 0.0969 & \cellcolor{lightgray}0.1091 
& 69.43 & 3.59 & 45.33 & 86.89 & \cellcolor{gray2}23.49 & 0.6092 & 0.3535 & \cellcolor{lightgray}0.4813 \\ 

SalUn~\cite{fan2024salun} 
& 89.89 & 24.73 & 80.06 & 50.12 & \cellcolor{gray2}21.74 & 0.4803 & 0.1581 & \cellcolor{lightgray}0.3192 
& 91.04 & 47.17 & 58.33 & 81.92 & \cellcolor{gray2}24.49 & 0.5402 & 0.2441 & \cellcolor{lightgray}0.3922 \\ 

LaVA 
& 98.61 & 2.70 & 90.98 & 9.36 & \cellcolor{gray2}{\color{blush}\textbf{1.13}} & 0.0660 & 0.0533 & \cellcolor{lightgray}{\color{blush}\textbf{0.0596}} 
& 89.66 & 4.38 & 61.15 & 59.69 & \cellcolor{gray2}{\color{blush}\textbf{7.88}} & 0.3577 & 0.2352 & \cellcolor{lightgray}{\color{blush}\textbf{0.2965}} \\ 

\bottomrule \bottomrule
\end{tabular}%
}
\end{table*}

On the CIFAR-10 dataset, LaVA achieves the best overall results across all primary metrics. It reduces the inter-class error to 9.36, closely matching the retrained model’s 8.25, while maintaining a high remaining set accuracy of 98.61. Most notably, LaVA secures the top rank in both the performance gap (1.13) and average JS divergence (0.0596).
On CIFAR-100, LaVA continues to demonstrate its effectiveness in rectifying label confusion at scale. It achieves the lowest performance gap of 7.88 and average JS divergence of 0.2965, outperforming the second-best method Bad-T (Avg. 12.82, Avg. JS 0.2993).
Compared to baselines like $\ell_1$-sparse, which suffers a severe drop in remaining set accuracy (69.43) on CIFAR-100, LaVA exhibits remarkable resilience in data-constrained environments.
LaVA’s superior performance in both Avg. Gap and Avg. JS across datasets confirms its effectiveness in precisely identifying and rectifying erroneously learned features.

\begin{table*}[htbp]
\centering
\belowrulesep=0pt
\aboverulesep=0pt
\renewcommand{\arraystretch}{1.1}
\caption{Unlearning evaluation in the \textbf{backdoor removal} scenario (5\% $D_r$) on \textbf{CIFAR-10} and \textbf{Tiny-ImageNet} using VGG-16.}
\label{tb:backdoor}
\resizebox{1.0\textwidth}{!}{%
\begin{tabular}{@{}lcccccccc|cccccccc@{}}
\toprule \toprule
\multirow{2}{*}{Method} & \multicolumn{8}{c|}{CIFAR-10 (5\% $D_r$)} & \multicolumn{8}{c}{Tiny-ImageNet (5\% $D_r$)} \\ 
\cmidrule{2-9} \cmidrule{10-17}
& Acc($D_r$) & Acc($D_f$) & Acc($D_t$) & ASR & \cellcolor{gray2}Avg.($\downarrow$) & JS($D_f$) & JS($D_t$) & \cellcolor{lightgray}Avg. JS($\downarrow$) 
& Acc($D_r$) & Acc($D_f$) & Acc($D_t$) & ASR & \cellcolor{gray2}Avg.($\downarrow$) & JS($D_f$) & JS($D_t$) & \cellcolor{lightgray}Avg. JS($\downarrow$) \\ 
\midrule

Retrain 
& 98.95 & 10.57 & 91.06 & 1.60 & \cellcolor{gray2}- & - & - & \cellcolor{lightgray}- 
& 82.38 & 0.29 & 47.86 & 0.09 & \cellcolor{gray2}- & - & - & \cellcolor{lightgray}- \\ 
\midrule

Finetune 
& 96.31 & 54.97 & 89.60 & 67.42 & \cellcolor{gray2}28.58 & 0.2778 & 0.1957 & \cellcolor{lightgray}0.2367 
& 76.37 & 0.35 & 48.37 & 0.16 & \cellcolor{gray2}1.66 & 0.3213 & 0.3134 & \cellcolor{lightgray}0.3174 \\ 

CF-k~\cite{goel2022towards} 
& 98.89 & 99.70 & 91.26 & 97.60 & \cellcolor{gray2}46.35 & 0.6132 & 0.2573 & \cellcolor{lightgray}0.4353 
& 94.84 & 0.40 & 54.64 & 0.12 & \cellcolor{gray2}4.84 & 0.3338 & 0.2933 & \cellcolor{lightgray}0.3136 \\ 

EU-k~\cite{goel2022towards} 
& 98.88 & 99.67 & 91.21 & 97.62 & \cellcolor{gray2}46.34 & 0.6133 & 0.2579 & \cellcolor{lightgray}0.4356 
& 81.78 & 0.37 & 49.78 & 0.11 & \cellcolor{gray2}{\color{blush} \textbf{0.65}} & 0.3107 & 0.2992 & \cellcolor{lightgray}{\color{blush} \textbf{0.3050}} \\ 

NegGrad+~\cite{kurmanji2024towards} 
& 96.06 & 11.28 & 89.03 & 2.30 & \cellcolor{gray2}\textbf{1.58} & 0.0755 & 0.0700 & \cellcolor{lightgray}\textbf{0.0727} 
& 77.59 & 0.36 & 48.61 & 0.12 & \cellcolor{gray2}1.41 & 0.3246 & 0.3146 & \cellcolor{lightgray}0.3196 \\ 

Fisher~\cite{golatkar2020eternal} 
& 98.77 & 99.70 & 91.23 & 97.27 & \cellcolor{gray2}46.29 & 0.6126 & 0.2562 & \cellcolor{lightgray}0.4344 
& 88.80 & 0.38 & 50.97 & 0.17 & \cellcolor{gray2}2.42 & 0.3299 & 0.3050 & \cellcolor{lightgray}0.3174 \\ 

Bad-T~\cite{chundawat2023can} 
& 98.69 & 29.99 & 91.13 & 36.83 & \cellcolor{gray2}13.74 & 0.4984 & 0.2035 & \cellcolor{lightgray}0.3509 
& 76.93 & 0.28 & 42.82 & 0.06 & \cellcolor{gray2}2.64 & 0.4313 & 0.3746 & \cellcolor{lightgray}0.4029 \\ 

Scrub~\cite{kurmanji2024towards} 
& 24.69 & 0.00 & 23.78 & 0.00 & \cellcolor{gray2}38.43 & 0.5155 & 0.5107 & \cellcolor{lightgray}0.5131 
& 94.25 & 0.38 & 54.31 & 0.10 & \cellcolor{gray2}4.60 & 0.3306 & 0.2928 & \cellcolor{lightgray}0.3117 \\ 

$\ell_1$-sparse~\cite{jia2023model} 
& 86.05 & 34.76 & 80.76 & 39.44 & \cellcolor{gray2}21.30 & 0.2059 & 0.1227 & \cellcolor{lightgray}0.1643 
& 75.43 & 0.34 & 48.10 & 0.12 & \cellcolor{gray2}1.82 & 0.3202 & 0.3140 & \cellcolor{lightgray}0.3171 \\ 

SalUn~\cite{fan2024salun} 
& 96.07 & 0.05 & 88.91 & 0.00 & \cellcolor{gray2}4.29 & 0.5017 & 0.2033 & \cellcolor{lightgray}0.3525 
& 61.00 & 0.00 & 36.72 & 0.00 & \cellcolor{gray2}8.23 & 0.6008 & 0.4472 & \cellcolor{lightgray}0.5240 \\ 

LaVA 
& 98.78 & 10.11 & 91.40 & 0.73 & \cellcolor{gray2}{\color{blush} \textbf{0.46}} & 0.0573 & 0.0542 & \cellcolor{lightgray}{\color{blush} \textbf{0.0558}} 
& 85.06 & 0.24 & 50.37 & 0.11 & \cellcolor{gray2}\textbf{1.31} & 0.3188 & 0.3000 & \cellcolor{lightgray}\textbf{0.3094} \\ 

\bottomrule \bottomrule
\end{tabular}%
}
\end{table*}

\subsection{Backdoor removal}

In this section, we assess the performance of LaVA in the backdoor removal scenario, aiming to restore model integrity by eliminating poisoned samples and hidden triggers.
Table~\ref{tb:backdoor} reports results for the backdoor removal scenario.
On CIFAR-10, LaVA achieves the lowest performance gap and Avg.~JS while reducing the ASR to a negligible 0.73\%, demonstrating that the learnable vector composition effectively isolates malicious parameter 
adjustments without collapsing model utility---unlike Scrub, which suffers
catastrophic degradation (Acc($D_r$)=24.69).                             
On Tiny-ImageNet, LaVA maintains competitive performance (Avg.~1.31, Avg. JS~0.3094), ranking second only to EU-k; however, EU-k fails consistently 
in other scenarios (e.g., class-wise forgetting on Tiny-ImageNet: Avg.~34.50), whereas LaVA remains stable across all settings.



\subsection{Sensitivity analysis of $D_r$ ratio} 

\begin{figure*}[htbp]
\centering
\includegraphics[width=1.0\textwidth]{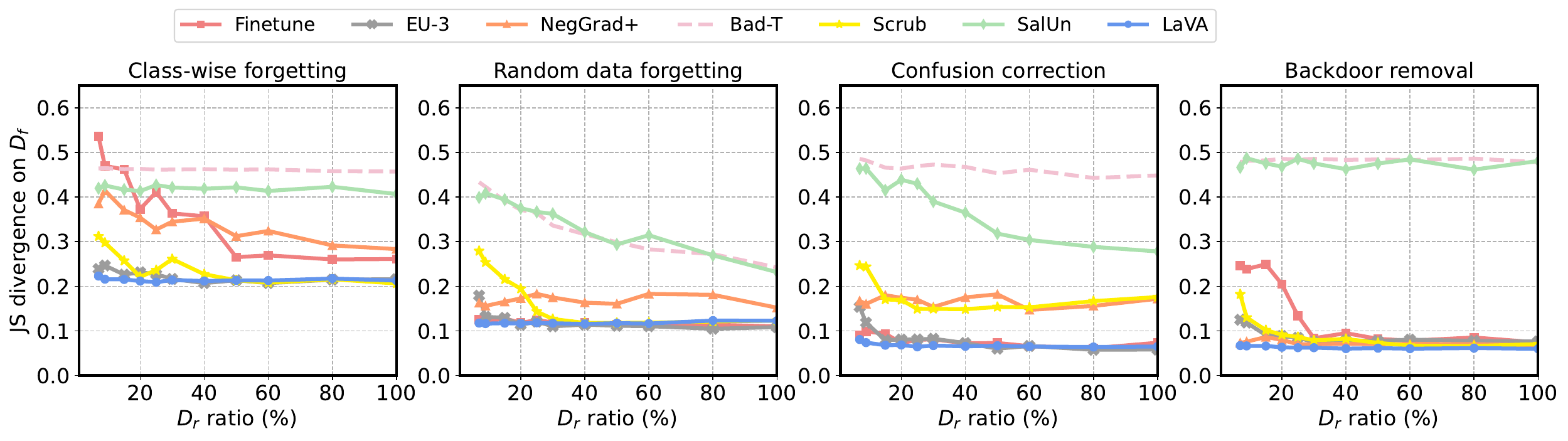} 
\caption{Performance impact of available $D_r$ ratios on JS divergence ($D_f$) across different unlearning scenarios with ResNet-18 on CIFAR-10.}
\label{fig:few}
\end{figure*}

The Fig.~\ref{fig:few} depicts the impact of varying  $D_r$ ratios on model performance across the four evaluated unlearning scenarios.
The JS divergence on $D_f$ is plotted as a function of the remaining data ratio ($D_r$).
In the class-wise and random data forgetting scenarios, LaVA consistently maintains the lowest JS divergence across all data ratios.
As the $D_r$ decreases, LaVA’s curve remains stable, indicating its superior performance.
In contrast, other unlearning methods, such as NegGrad+, exhibit an increase in JS divergence as data availability diminishes, showing a degradation in performance.
In the confusion correction and backdoor removal scenarios, which aims to eliminate the effects of malicious data, LaVA performs exceptionally well.
The JS divergence for LaVA remains consistently low across various $D_r$ ratios, outperforming most of the other methods, particularly SalUn and Fine-tune, which exhibit notable increases in divergence as $D_r$ decreases.
LaVA’s performance across these scenarios establishes it as a promising solution for MU tasks in data-constrained environments.
\vspace{-5pt}

\subsection{Model Analysis and Discussions}

To isolate the contribution of each component in LaVA, we ablate four variants: removing $\delta_f$, removing $\delta_r$, removing gradient projection (GP), and replacing layer-wise scaling with a single global scalar. Table~\ref{tb:ablation} reports the Avg.~JS across four scenarios. The central finding is that \textbf{layer-wise scaling is the most impactful design choice}, followed by the dual-vector formulation, while GP provides complementary gains on complex tasks.

\vspace{-5pt}
\begin{table*}[htbp]
\centering
\belowrulesep=0pt
\aboverulesep=0pt
\renewcommand{\arraystretch}{1.2}
\caption{JS divergence of different variants (100$\% D_r$) with ResNet-18.
}
\label{tb:ablation}
\resizebox{0.95\textwidth}{!}{%
\begin{tabular}{@{}c|l|ccc|ccc|ccc|ccc@{}}
\toprule \toprule
 & \multicolumn{1}{c|}{} & \multicolumn{3}{c|}{Class-wise forgetting} & \multicolumn{3}{c|}{Random data forgetting} & \multicolumn{3}{c|}{Confusion correction} & \multicolumn{3}{c}{Backdoor removal} \\
\multirow{-2}{*}{Dataset} & \multicolumn{1}{c|}{\multirow{-2}{*}{Variant}} & JS($D_f$) & JS($D_t$) & \cellcolor{lightgray}Avg. JS($\downarrow$) & JS($D_f$) & JS($D_t$) & \cellcolor{lightgray}Avg. JS($\downarrow$) & JS($D_f$) & JS($D_t$) & \cellcolor{lightgray}Avg. JS($\downarrow$) & JS($D_f$) & JS($D_t$) & \multicolumn{1}{c}{\cellcolor{lightgray}Avg. JS($\downarrow$)} \\ \midrule
 & $w/o$ $\delta_{r}$ & 0.2469 & 0.0397 & \cellcolor{lightgray}0.1433 & 0.1163 & 0.0455 & \cellcolor{lightgray}\color{blush} \textbf{0.0809} & 0.0785 & 0.0593 & \cellcolor{lightgray}0.0689 & 0.0658 & 0.0550 & \multicolumn{1}{c}{\cellcolor{lightgray}0.0604} \\
 & $w/o$ $\delta_{f}$ & 0.2900 & 0.0389 & \cellcolor{lightgray}0.1644 & 0.1211 & 0.0422 & \cellcolor{lightgray}0.0817 & 0.0682 & 0.0510 & \cellcolor{lightgray}0.0596 & 0.0697 & 0.0568 & \multicolumn{1}{c}{\cellcolor{lightgray}0.0633} \\
 & $w/o$ GP & 0.2162 & 0.0372 & \cellcolor{lightgray}\color{blush} \textbf{0.1267} & 0.1259 & 0.0429 & \cellcolor{lightgray}0.0844 & 0.0611 & 0.0489 & \cellcolor{lightgray}\color{blush} \textbf{0.0550} & 0.0561 & 0.0494 & \multicolumn{1}{c}{\cellcolor{lightgray}\color{blush} \textbf{0.0528}} \\
 & Single weight & 0.3153 & 0.0571 & \cellcolor{lightgray}0.1862 & 0.1281 & 0.0516 & \cellcolor{lightgray}0.0898 & 0.0683 & 0.0679 & \cellcolor{lightgray}0.0681 & 0.0585 & 0.0523 & \multicolumn{1}{c}{\cellcolor{lightgray}0.0554} \\
\multirow{-5}{*}{CIFAR-10} & Ours & 0.2164 & 0.0372 & \cellcolor{lightgray}0.1268 & 0.1246 & 0.0425 & \cellcolor{lightgray}0.0835 & 0.0612 & 0.0489 & \cellcolor{lightgray}\color{blush} \textbf{0.0550} & 0.0563 & 0.0510 & \multicolumn{1}{c}{\cellcolor{lightgray}0.0536} \\ \midrule
 & $w/o$ $\delta_{r}$ & 0.3070 & 0.1372 & \cellcolor{lightgray}0.2221 & 0.2589 & 0.1409 & \cellcolor{lightgray}0.1999 & 0.3466 & 0.1761 & \cellcolor{lightgray}0.2613 & 0.1885 & 0.1562 & \multicolumn{1}{c}{\cellcolor{lightgray}0.1724} \\
 & $w/o$ $\delta_{f}$ & 0.6653 & 0.1290 & \cellcolor{lightgray}0.3971 & 0.2882 & 0.1346 & \cellcolor{lightgray}0.2114 & 0.6171 & 0.1670 & \cellcolor{lightgray}0.3921 & 0.1883 & 0.1516 & \multicolumn{1}{c}{\cellcolor{lightgray}0.1700} \\
 & $w/o$ GP & 0.2993 & 0.1357 & \cellcolor{lightgray}0.2175 & 0.2708 & 0.1362 & \cellcolor{lightgray}0.2035 & 0.2807 & 0.1515 & \cellcolor{lightgray}0.2161 & 0.1780 & 0.1494 & \multicolumn{1}{c}{\cellcolor{lightgray}\color{blush} \textbf{0.1637}} \\
 & Single weight & 0.3828 & 0.1893 & \cellcolor{lightgray}0.2860 & 0.2867 & 0.1797 & \cellcolor{lightgray}0.2332 & 0.3656 & 0.1798 & \cellcolor{lightgray}0.2727 & 0.1888 & 0.1680 & \multicolumn{1}{c}{\cellcolor{lightgray}0.1784} \\
\multirow{-5}{*}{CIFAR-100} & Ours & 0.2941 & 0.1333 & \cellcolor{lightgray}\color{blush} \textbf{0.2137} & 0.2549 & 0.1400 & \cellcolor{lightgray}\color{blush} \textbf{0.1975} & 0.2510 & 0.1624 & \cellcolor{lightgray}\color{blush} \textbf{0.2067} & 0.1809 & 0.1496 & \multicolumn{1}{c}{\cellcolor{lightgray}0.1653} \\ \bottomrule \bottomrule
\end{tabular}%
}
\end{table*}
\vspace{-5pt}
\textbf{Layer-wise scaling is essential.}
The Single Weight variant, which replaces per-layer $(\bm{\alpha}, \bm{\beta})$ with global scalars, incurs the largest degradation across all ablations.
On CIFAR-10, Avg.~JS in class-wise forgetting rises from 0.1268 to 0.1862 (+47\%); on CIFAR-100, it rises from 0.2137 to 0.2860.
This confirms that different layers contribute heterogeneously to forgetting and retention, and a single scalar cannot accommodate this variation.
This finding is further corroborated by a per-sample probability alignment analysis (Appendix~B).

\textbf{Both vectors are necessary, with $\delta_f$ being more critical.}
Removing $\delta_f$ causes the most severe degradation among the two vectors: on CIFAR-100 class-wise forgetting, Avg.~JS increases from 0.2137 to 0.3971 (+86\%), as the model loses the explicit signal for directional forgetting.
Removing $\delta_r$ leads to a moderate increase (0.2137$\to$0.2221), indicating that $\delta_r$ plays a complementary role in preserving remaining-data representation. The asymmetry is intuitive: without $\delta_f$, the model lacks a forgetting direction entirely; without $\delta_r$, the remaining objective can still be partially served through the loss function.

\textbf{Gradient projection provides task-dependent gains.} On CIFAR-10, removing GP yields negligible changes across all four scenarios, indicating that the weighted loss in Eq.~\ref{eq:loss} already suffices to coordinate the two objectives when the number of classes is small and gradient conflicts are mild.           
On CIFAR-100, GP consistently improves performance in three of four scenarios, with gains scaling with task entanglement: the largest improvement appears in confusion correction, where mislabeled samples create the most severe forgetting--retention conflict.            The sole exception on both datasets is backdoor removal, where the poisoned samples form an isolated cluster in parameter space defined by the artificial trigger, resulting in naturally aligned gradients that require no projection.
These results suggest that GP is most beneficial when $\nabla \mathcal{L}_f$  and $\nabla \mathcal{L}_r$ frequently conflict in direction---a condition that intensifies with dataset complexity and class-level entanglement between $D_f$ and $D_r$.

\begin{figure}[htbp]
\centering
\includegraphics[width=0.7\textwidth]{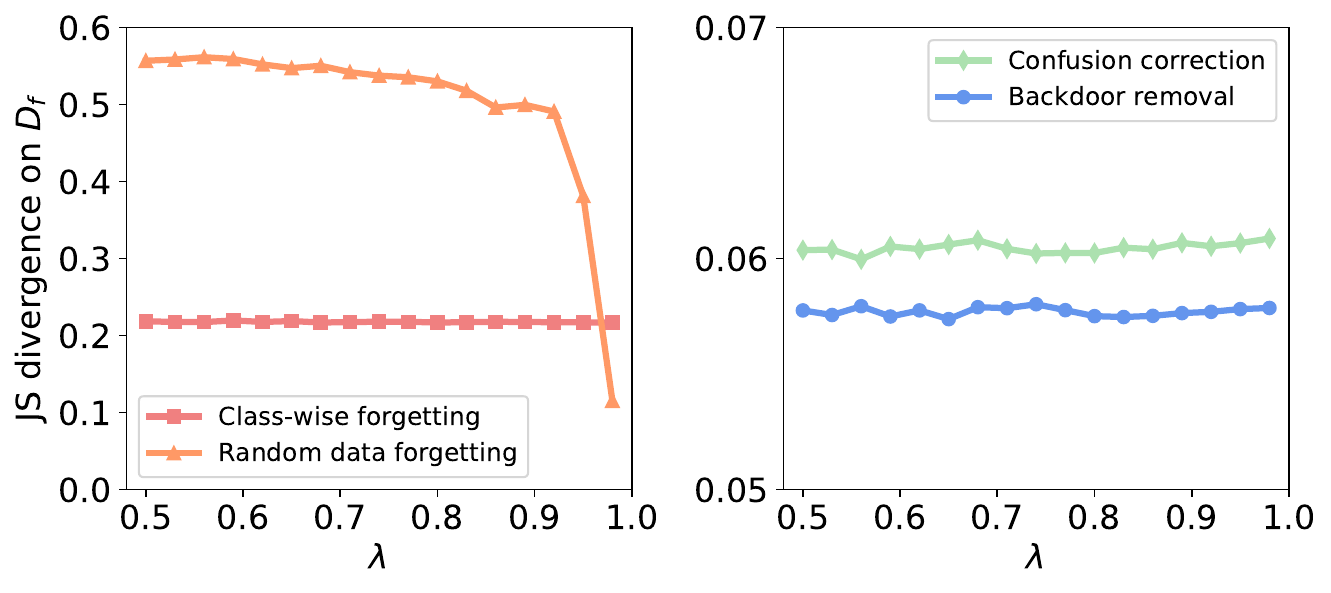} 
\vspace{-8pt}
\caption{Sensitivity analysis on $\lambda$ in Eq.~\ref{eq:loss} across different unlearning scenarios with ResNet-18 on CIFAR-10.}
\label{fig:lamda}
\end{figure}

\textbf{Sensitivity analysis of $\lambda$.} As shown in Fig.~\ref{fig:lamda}, LaVA is robust to $\lambda$ in three of four scenarios (class-wise, confusion correction, backdoor removal), where JS divergence remains nearly flat across the search range.
The exception is random data forgetting, where JS divergence fluctuates noticeably and drops sharply near $\lambda=1.0$, reflecting the inherent difficulty of balancing forgetting and retention when the forget and retain samples share the same classes.

\section{Conclusion}
In this paper, we design a flexible and general unlearning method called LaVA.
The core intuition behind LaVA is that the goal of machine unlearning is two-fold: to effectively remove the influence of specific data while preserving the original capabilities of the model.
LaVA employs two vectors to represent parameter adjustments in the corresponding directions and assigns learnable scaling terms to each layer of the model.
Considering the low-dimensional nature of the optimizable parameters, LaVA can be integrated with various objective functions and optimization strategies, offering a versatile and general framework for implementing machine unlearning.
Furthermore, we analyze the limitations of performance-level and parameter-level metrics, which fall short of accurately assessing the similarity between models.
We propose using JS divergence as the primary evaluation metric, which facilitates more detailed comparisons and analyses of future unlearning algorithms.
We demonstrate the effectiveness and robustness of LaVA across a wide range of experimental settings, even under the realistic assumption of limited data availability.

\textbf{Limitations.}                                               
Despite these promising results, our evaluation is limited to small-scale classification benchmarks.                    
Extending LaVA to large-scale models is an important direction for future work. 
 
\noindent
\textbf{Acknowledgments.}
This work was funded by the National Natural Science Foundation of China under Grants 62376265, 62502514, 62276256 and U2441251, Beijing Natural Science Foundation Z260008, and National Cyber Security-National Science and Technology Major Project 2026ZD1500301.

\bibliographystyle{LaTeX2e_Proceedings_Templates/splncs04}
\bibliography{LaTeX2e_Proceedings_Templates/mybib}

\newpage
\appendix
\renewcommand{\thefigure}{\Alph{section}.\arabic{figure}}
\renewcommand{\thetable}{\Alph{section}.\arabic{table}}
\setcounter{figure}{0}
\setcounter{table}{0}

This supplementary material is organized as follows:
\begin{itemize}[leftmargin=2em, labelsep=0.5em]
    \item \textbf{\ref{ap:exp} Experiment Details}: provides experiment details, including dataset splits, hyperparameters, and evaluation metrics.
    \item \textbf{\ref{ap:persample} Per-Sample Probability Alignment Analysis}: presents a per-sample probability alignment analysis that empirically validates the theoretical predictions, with detailed comparisons across methods and ablation variants.
    \item \textbf{\ref{ap:vis} GradCAM Visualization}: provides GradCAM visualizations showing that LaVA achieves forgetting at the feature level.
\end{itemize}

\section{Experiment Details}
\label{ap:exp}
\textbf{Dataset splits.}
For CIFAR-10, CIFAR-100 and Tiny-ImageNet, we implement different dataset splits for each forgetting scenario.
In the class-wise forgetting scenario, we remove class 0 from CIFAR-10 and classes 0–19 from Tiny-ImageNet.
For random data forgetting, we randomly select 50\% of the data from classes 3 \& 5 in CIFAR-10, and from classes 0–19 in CIFAR-100.
In the confusion correction scenario, we apply a 50\% confusion ratio, selecting classes 0 \& 1 from CIFAR-10 and classes 0–19 from CIFAR-100, where label flipping is performed between each pair of classes.
Finally, in the backdoor removal scenario, we target class 0 and randomly select 5\% of images from the entire training dataset.
For CIFAR-10, a 5x5 white square is inserted as a backdoor trigger~\cite{gu2019badnets}, while for Tiny-ImageNet, a 10x10 white square is used as the backdoor trigger.

\textbf{Details for LaVA.}
For class-wise forgetting and random data forgetting, we fine-tune $ \theta_o $ on $ D_f $ and $ D_r $ for 3 epochs with a learning rate of 0.001.
For confusion correction and backdoor removal, we fine-tune $ \theta_o $ on $ D_f $ and $ D_r $ with a learning rate of 0.01 to better address the specific challenges of these tasks.
The parameter $ \lambda $, which balances the loss function, is determined through a line search within the interval $[0.90, 1.00]$.
Additionally, for optimizing the scaling terms $ \bm{\alpha} $ and $ \bm{\beta} $, we set the learning rate to 0.1 and perform 10 epochs of fine-tuning.
The boundary term, BOUND, in $ \mathcal{L}_f $ is set to 9.5 to ensure stable unlearning behavior.

\textbf{Evaluation.}
We employ the JS between the output probability distributions of $ \theta_u $ and $ \theta_r $ as the primary metric.
Additionally, we report the accuracy metric and confidence-based MIA results from prior studies~\cite{jia2023model,fan2024salun} to further assess the privacy risks associated with model outputs.
To provide a more comprehensive evaluation, we also introduce interclass-error (IC-Err)~\cite{kurmanji2024towards} and the attack success rate (ASR) of backdoor attacks as auxiliary metrics.
Finally, we compute the average performance gap between each unlearning method and the retrained model across all considered metrics to facilitate direct comparisons. 
Specifically, the average performance gap is defined as:
 $\text{Avg.} = \frac{1}{|M|} \sum_{m \in M} | \text{Metric}_m(\theta_u) - \text{Metric}_m(\theta_r) |$,
where $M=\{{Acc(D_r),Acc(D_f),Acc(D_t), MIA}\}$. This metric quantifies the overall behavioral deviation from the gold standard. 
Similarly, we define the Avg. JS as the simple average of the JS divergence calculated on the forgetting and testing subsets:$\text{Avg. JS} = \frac{1}{2} ( JS_{D_f}(\theta_u \parallel \theta_r) + JS_{D_t}(\theta_u \parallel \theta_r) ).$

\section{Per-Sample Probability Alignment Analysis}
\label{ap:persample}

\subsection{Motivation and Protocol}

 The aggregate metrics reported in the main paper (JS divergence, accuracy gap)
  measure population-level similarity to the retrained model but may mask per-sample deviations. Here we ask a more stringent question: \emph{does each individual test sample receive a similar probability assignment under the  unlearned model and the retrained model?}                                     
                                                                                
  \textbf{Protocol.} For each test sample $x_i$, we define the retrain reference label $y^*_i = \arg\max_c \, p_r(c \mid x_i)$, i.e., the class predicted with the highest confidence by the retrained model. We then extract the aligned probability values:
  \begin{equation}                                                              
      q_i^{(r)} = p_r(y^*_i \mid x_i), \quad q_i^{(m)} = p_m(y^*_i \mid x_i),
  \end{equation}
  where $p_r(\cdot \mid x_i)$ and $p_m(\cdot \mid x_i)$ denote the output probability distributions of the retrained model and unlearning method $m$, respectively. $q_i^{(r)}$ is the confidence that the retrained model assigns to its own top-1 prediction, and $q_i^{(m)}$ is the confidence that method $m$ assigns to the same class. If method $m$ functionally replicates retraining, the pairs $(q_i^{(r)}, q_i^{(m)})$ should concentrate near the diagonal $y =x$. We quantify alignment via:                                              
  \begin{equation}                                                              
      \text{MAE} = \frac{1}{N}\sum_{i=1}^N |q_i^{(m)} - q_i^{(r)}|, \quad
      \text{RMSE} = \sqrt{\frac{1}{N}\sum_{i=1}^N (q_i^{(m)} - q_i^{(r)})^2}.   
  \end{equation}                                                                
  We additionally report the area under the absolute error CDF curve (AUC), defined as $\text{AUC} = \int_0^1 P(|e_i| \leq t) \, dt$, where  $e_i = q_i^{(m)} - q_i^{(r)}$. Higher AUC indicates tighter concentration around zero residual. Results are stratified into three splits: all test samples, forget-only ($D_f$ class), and retain-only (remaining classes).

\subsection{Results}

Table~\ref{tb:persample} reports the complete per-sample alignment metrics.

\begin{table}[htbp]
\centering
\renewcommand{\arraystretch}{1.15}
\caption{Per-sample probability alignment with the retrained model (CIFAR-10, class-wise forgetting, ResNet-18). Lower MAE/RMSE and higher AUC indicate closer approximation to retraining.}
\label{tb:persample}
\resizebox{0.98\textwidth}{!}{%
\begin{tabular}{@{}l|ccc|ccc|ccc@{}}
\toprule \toprule
\multirow{2}{*}{Method} & \multicolumn{3}{c|}{All} & \multicolumn{3}{c|}{Forget-only ($D_f$)} & \multicolumn{3}{c}{Retain-only ($D_r$)} \\
\cmidrule{2-4} \cmidrule{5-7} \cmidrule{8-10}
 & MAE$\downarrow$ & RMSE$\downarrow$ & AUC$\uparrow$ & MAE$\downarrow$ & RMSE$\downarrow$ & AUC$\uparrow$ & MAE$\downarrow$ & RMSE$\downarrow$ & AUC$\uparrow$ \\
\midrule
\textbf{LaVA} & \textbf{0.113} & \textbf{0.272} & \textbf{0.885} & \textbf{0.384} & \textbf{0.508} & \textbf{0.616} & \textbf{0.079} & \textbf{0.222} & \textbf{0.919} \\
Fisher & 0.126 & 0.285 & 0.872 & 0.494 & 0.577 & 0.505 & 0.082 & 0.223 & 0.916 \\
Single-Weight & 0.151 & 0.331 & 0.848 & 0.651 & 0.734 & 0.349 & 0.094 & 0.246 & 0.904 \\
L1-Sparse & 0.150 & 0.317 & 0.850 & 0.667 & 0.727 & 0.333 & 0.091 & 0.225 & 0.908 \\
NegGrad+ & 0.164 & 0.346 & 0.835 & 0.628 & 0.713 & 0.372 & 0.108 & 0.268 & 0.891 \\
SalUn & 0.191 & 0.361 & 0.808 & 0.722 & 0.748 & 0.278 & 0.120 & 0.269 & 0.879 \\
\bottomrule \bottomrule
\end{tabular}%
}
\end{table}

\subsection{Analysis and Discussion}

\textbf{LaVA achieves the tightest per-sample alignment across all splits.}
On the full test set, LaVA attains an MAE of 0.113 and an AUC of 0.885, outperforming the next-best method (Fisher: MAE 0.126, AUC 0.872). This demonstrates that LaVA's superiority observed in aggregate JS divergence (main paper) is not an artifact of averaging but reflects genuine per-sample fidelity to the retrained model.

\textbf{The advantage is most pronounced on the forget split.}
The forget-only split reveals a striking separation: LaVA achieves an AUC of 0.616, while the second-best method (Fisher) reaches only 0.505---a 22\% absolute gap. Methods that directly modify parameters in full space (SalUn: 0.278, L1-Sparse: 0.333) perform particularly poorly on this split.

\begin{figure}[ht]
\centering
\includegraphics[width=0.7\textwidth]{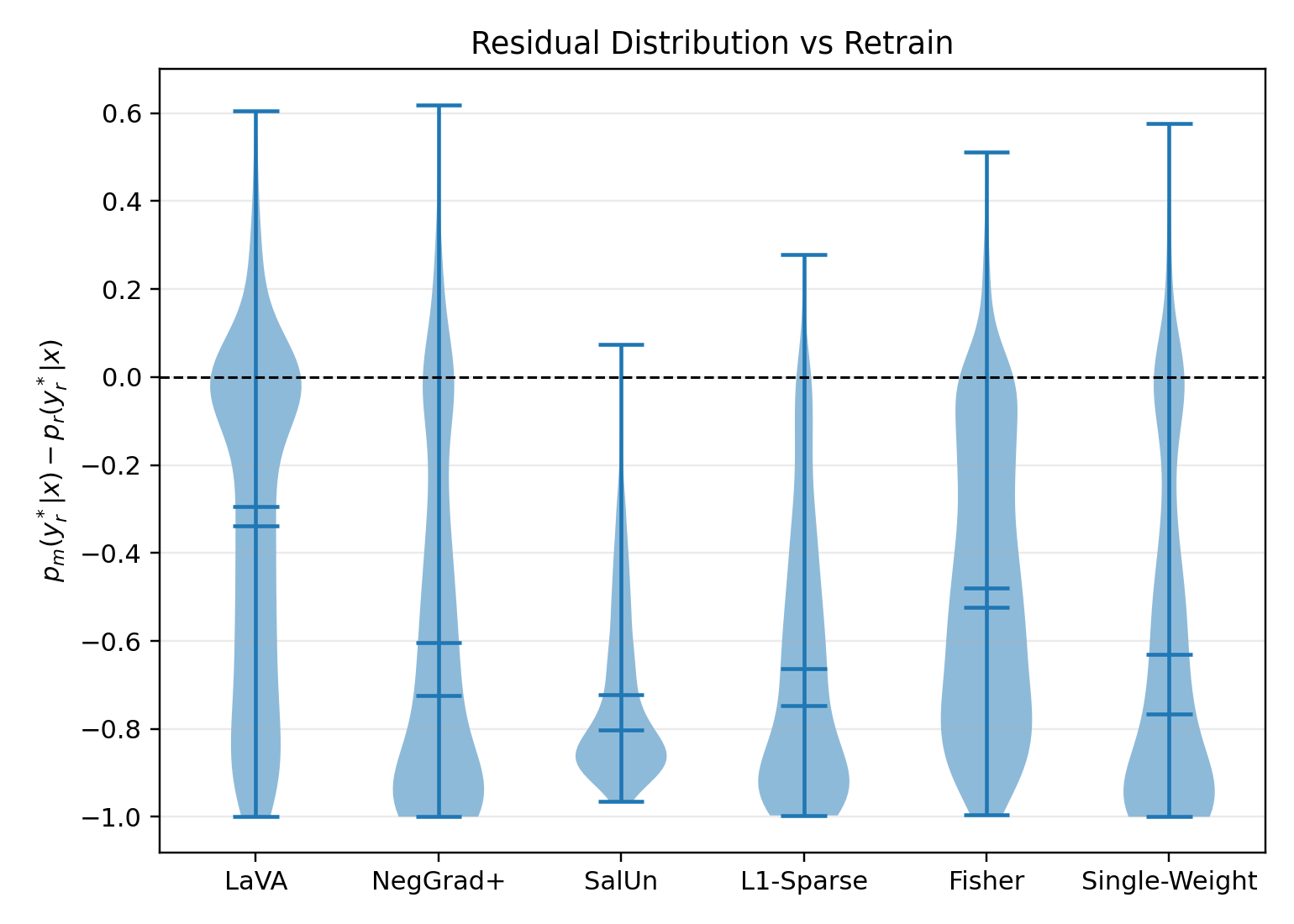}
\caption{Residual distribution $e_i = p_m(y^*_r | x_i) - p_r(y^*_r | x_i)$ on the forget-only split. Methods with mass concentrated near $-1$ systematically over-forget relative to the retrained model. LaVA's distribution is centered closest to zero, indicating faithful probability alignment.}
\label{fig:violin_forget}
\end{figure}

The residual violin plots (Fig.~\ref{fig:violin_forget}) expose the mechanism behind this gap. SalUn, L1-Sparse, and Single-Weight exhibit residual distributions heavily concentrated near $-0.8$ to $-1.0$, indicating systematic \emph{over-forgetting}: these methods assign near-zero probability to forget-class samples, whereas the retrained model---which simply was never trained on those samples---still assigns moderate probabilities based on visual similarity to other classes. LaVA's residual distribution is centered closer to zero with broader support, indicating that it faithfully reproduces the retrained model's nuanced treatment of forget-class samples rather than crudely zeroing out their probabilities.

\textbf{Layer-wise scaling is the decisive factor.}
The Single-Weight variant, which uses the same vector arithmetic framework but replaces layer-wise $(\bm{\alpha}, \bm{\beta})$ with global scalars $(a, b)$, degrades dramatically on the forget split: its AUC drops from 0.616 to 0.349 (a 43\% relative decline), falling to the level of L1-Sparse (0.333) and NegGrad+ (0.372). On the retain split, the degradation is more moderate (0.919 $\to$ 0.904), confirming that layer-wise adaptation is specifically critical for calibrating the \emph{degree} of forgetting.
This empirical finding confirms the ablation results in the main paper (Table~5): because different layers contribute heterogeneously to the forgetting objective, a single global scalar cannot simultaneously achieve appropriate forgetting in deeper layers while preserving representation quality in earlier layers. The layer-wise formulation resolves this tension by allowing each layer to independently calibrate its contribution.

\begin{figure}[ht]
\centering
\includegraphics[width=0.6\textwidth]{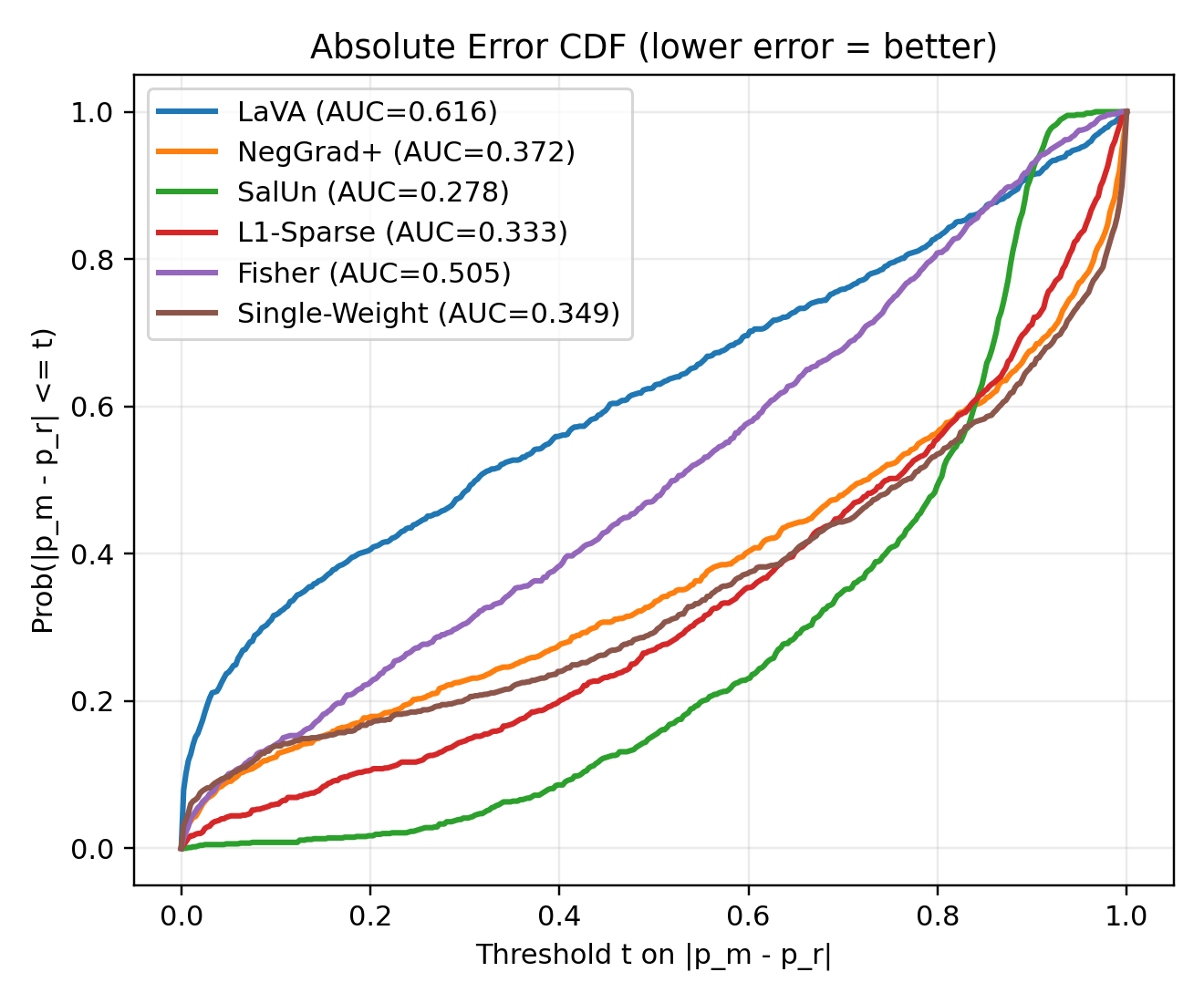} 
\caption{
Cumulative distribution of absolute residuals on the forget split. For each threshold $t$, the curve shows the fraction of samples with $|e_i| \leq t$. 
Higher curves indicate better alignment with the retrained model. LaVA dominates all methods with a clear margin; Single-Weight collapses to the level of L1-Sparse and NegGrad+, confirming that layer-wise scaling is the decisive design choice.
}
\label{fig:cdf_forget}
\end{figure}

\textbf{Absolute error CDF reveals per-sample error concentration.}
To complement the violin plots, we plot the cumulative distribution function (CDF) of absolute residuals on the forget split (Fig.~\ref{fig:cdf_forget}). 
For each error threshold $t \in [0, 1]$, the CDF reports the fraction of samples whose absolute error $|e_i|$ does not exceed $t$: a curve that rises faster indicates more samples concentrated at small errors, and thus better alignment with the retrained model.
LaVA dominates all other methods across the entire threshold range, followed by Fisher. 
At the other end, SalUn exhibits the slowest-rising curve, reflecting its tendency to over-correct the forget-class outputs toward degenerate distributions far from the retrained model's behaviour.
The separation between methods is strikingly large on the forget split: LaVA's AUC exceeds the second-best method (Fisher) by 0.111, and surpasses gradient-based approaches (NegGrad+ 0.372, L1-Sparse 0.333, SalUn 0.278) by 0.24--0.34 in absolute terms. 
This pronounced gap directly visualises the core claim that LaVA reproduces the retrained model's probability distribution on the samples that matter most for unlearning fidelity.
The Single-Weight variant degrades dramatically compared to the full LaVA---a 43\% relative decline in AUC---falling to the level of L1-Sparse (AUC=0.333) and NegGrad+ (AUC=0.372). 
This confirms that the layer-wise mechanism, rather than the vector arithmetic framework itself, is the decisive factor for achieving faithful per-sample alignment on the forget set.

\textbf{Relation to prior findings.}
Our observation that existing unlearning methods systematically over-forget is consistent with recent analyses by Foster~\etal~\cite{foster2024fast} and Fan~\etal~\cite{fan2024salun}, who note that gradient-based approaches tend to overcorrect on the forget set. However, prior work has only documented this phenomenon at the aggregate level (accuracy or MIA). Our per-sample analysis provides the first fine-grained evidence that this over-correction manifests as a systematic negative bias in the probability residual distribution, and that LaVA's layer-wise mechanism specifically corrects this bias.

\textbf{Alternative interpretation.}
One might argue that lower MAE on the forget split could be trivially achieved by an identity mapping (no unlearning at all). However, this interpretation is ruled out by LaVA's simultaneous achievement of 0\% accuracy on $D_f$ in the main experiments---the model \emph{does} forget the correct class assignments. What LaVA preserves is the probabilistic \emph{texture} of the retrained model's outputs: moderate confidence spread across remaining classes rather than a degenerate distribution concentrated on a single incorrect class. This distinction---forgetting the label while preserving distributional structure---is precisely what separates faithful approximate unlearning from crude parameter destruction.

\textbf{Summary.} The per-sample analysis reveals that LaVA's aggregate advantage stems from genuine per-sample fidelity rather than averaging artifacts. Two key findings emerge: (1)~existing methods systematically over-forget by assigning near-zero probability to forget-class samples, whereas LaVA faithfully reproduces the retrained model's moderate confidence distribution; (2)~layer-wise scaling is the decisive design choice---replacing it with a global scalar causes a 43\% AUC decline on the forget split, confirming that different layers require different degrees of forgetting and retention.

\section{GradCAM Visualization}
\label{ap:vis}
\begin{figure}[htbp]
  \centering
  \setlength{\tabcolsep}{0pt}
  \begin{tabular}{ccccc}
    \includegraphics[width=0.08\textwidth,keepaspectratio]{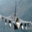} &
    \includegraphics[width=0.08\textwidth,keepaspectratio]{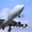} &
    \includegraphics[width=0.08\textwidth,keepaspectratio]{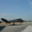} &
    \includegraphics[width=0.08\textwidth,keepaspectratio]{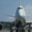} &
    \includegraphics[width=0.08\textwidth,keepaspectratio]{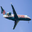} \\
    \multicolumn{5}{c}{(a) Input} \\
    \includegraphics[width=0.08\textwidth,keepaspectratio]{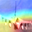} &
    \includegraphics[width=0.08\textwidth,keepaspectratio]{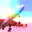} &
    \includegraphics[width=0.08\textwidth,keepaspectratio]{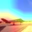} &
    \includegraphics[width=0.08\textwidth,keepaspectratio]{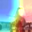} &
    \includegraphics[width=0.08\textwidth,keepaspectratio]{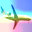} \\
    \multicolumn{5}{c}{(b) Output of Original model} \\
    \includegraphics[width=0.08\textwidth,keepaspectratio]{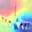} &
    \includegraphics[width=0.08\textwidth,keepaspectratio]{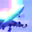} &
    \includegraphics[width=0.08\textwidth,keepaspectratio]{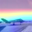} &
    \includegraphics[width=0.08\textwidth,keepaspectratio]{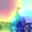} &
    \includegraphics[width=0.08\textwidth,keepaspectratio]{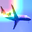} \\
    \multicolumn{5}{c}{(c) Output of LaVA} \\
  \end{tabular}
  \caption{GradCAM visualization of ResNet18 on CIFAR-10. }
  \label{fig:visualization_ap}
\end{figure}

To investigate the internal changes in model behavior, Fig.~\ref{fig:visualization_ap} illustrates the
GradCAM~\cite{selvaraju2017grad} visualization for ResNet18 on the CIFAR-10 dataset (Class-wise forgetting, class 0).
 While the original model identifies samples via critical discriminative features (e.g., aircraft wings and fuselages), LaVA demonstrates a notable departure from this behavior.
 The focus in LaVA becomes more diffuse, shifting to less informative regions that provide no discriminative cues for the forgotten class.
 This shift confirms that the unlearning process successfully alters the model's internal decision-making logic, ensuring that the influence of the forgetting data is not just masked at the output layer but fundamentally diminished within the feature extraction hierarchy.

\end{document}